\pdfoutput=1
\documentclass[10pt,a4paper]{article}
\usepackage[margin=1in]{geometry}
\usepackage{microtype}
\usepackage{natbib}
\usepackage{newpxtext}
\usepackage{newpxmath}
\usepackage{parskip}
\usepackage[most]{tcolorbox}
\usepackage{titlesec}

\DeclareEncodingSubset{TS1}{zpltlf}{0}

\AtEndPreamble{%
    \usepackage{hyperref}
    \definecolor{SamsungBlue}{HTML}{1428A0}
    \hypersetup{
        colorlinks=true,
        allcolors=SamsungBlue
    }
    \setlength{\parindent}{0pt}
    \setlength{\parskip}{1em}
    \linespread{1.1}
    \colorlet{AbstractBackground}{SamsungBlue!5}
    \titleformat{\section}{\normalfont\Large\bfseries}{\thesection}{8pt}{}
    \titleformat{\subsection}{\normalfont\normalsize\bfseries}{\thesubsection}{8pt}{}
}

\newcommand{\paperauthors}{Miles Williams, Rui Li, Young D. Kwon, Stylianos I. Venieris}
\newcommand{\paperaffiliation}{Samsung AI Center, Cambridge, UK}
\newcommand{\paperemail}{mil.williams@samsung.com}
\newcommand{\papermodels}{https://huggingface.co/collections/dai-cambridge/reprise}

\makeatletter
\renewcommand{\maketitle}{}
\renewenvironment{abstract}{%
    \begin{tcolorbox}[
        enhanced,
        colback=AbstractBackground,
        frame hidden,
        boxrule=0pt,
        boxsep=0pt,
        arc=8pt,
        left=20pt, right=20pt,
        top=20pt, bottom=20pt,
        after skip=20pt
    ]
        \includegraphics[height=24pt]{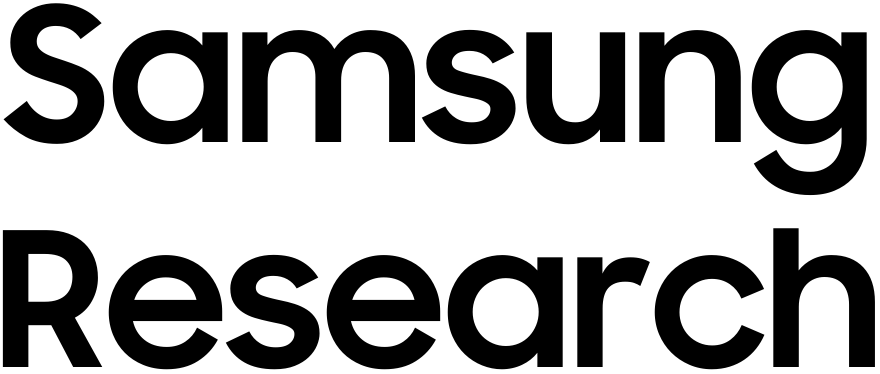}\par
        \vspace{16pt}
        
        {\linespread{1}\raggedright\LARGE\bfseries
        \@title\par
        }
        \vspace{16pt}
        
        {\bfseries\paperauthors\par}
        \vspace{4pt}
        
        {\small\color{black!60}
        \paperaffiliation\par
        }
        \vspace{16pt}
        
        \textbf{Abstract}\par\vspace{4pt}
        \noindent\ignorespaces
}{%
        \par
        \vspace{16pt}

        {\small\textbf{Correspondence}: \texttt{\paperemail}\par}
        \vspace{4pt}
        {\small\textbf{Models}: \href{\papermodels}{\texttt{\papermodels}}\par}
    \end{tcolorbox}
}
\makeatother

\usepackage{booktabs}
\usepackage[T1]{fontenc}
\usepackage{graphicx}
\usepackage[utf8]{inputenc}
\usepackage{siunitx}
\usepackage{subcaption}
\usepackage{xcolor}

\colorlet{negcolor}{red!75!black}
\colorlet{poscolor}{green!50!black}

\newcommand{\method}{Reprise}
\newcommand{\mechname}{Loop Residual Injection}
\newcommand{\mechabbr}{LRI}
\newcommand{\trainname}{Initial-policy Distillation}
\newcommand{\trainabbr}{IPD}

\newcommand{\bestval}[1]{\bfseries #1}
\newcommand{\negval}[1]{\color{negcolor}#1}
\newcommand{\posval}[1]{\color{poscolor}#1}

\newlength{\normaltabcolsep}

\newcolumntype{D}[1]{S[negative-color=negcolor, number-color=poscolor, table-format=#1, table-align-text-before=false, table-align-text-after=false]}
\newcolumntype{V}{S[table-column-width=1.18cm]}

\title{\method{}: Adapting Post-Trained \\ Reasoning Language Models for Looping}
\author{
\textbf{Miles Williams}\quad
\textbf{Rui Li}\quad
\textbf{Young D. Kwon}\quad
\textbf{Stylianos I. Venieris}\\\\
Samsung AI Center, Cambridge, UK\\
{\small \textbf{Correspondence:} mil.williams@samsung.com}
}

\begin{document}
\maketitle

\begin{abstract}
Looping offers a parameter-efficient approach for scaling language models. Through repeatedly applying a range of layers in latent space, the computational depth of the model can be expanded without increasing the model size. However, prior work primarily focuses on either training looped language models from scratch or adapting pre-trained base models. Training from scratch requires enormous computational resources, while adapting base models fails to meet the performance of post-trained models. Instead, we present \emph{\method{}}, a novel approach to convert existing language models into looped models. To the best of our knowledge, this is the first approach to adapt existing post-trained reasoning language models into looped models that outperform them on challenging reasoning tasks. \method{} comprises (1) \emph{\mechname{}}, an architectural mechanism to enable looping within existing models, and (2) \emph{\trainname{}}, a training method to adapt models via distillation on their own reasoning traces. Across a diverse suite of reasoning benchmarks, our approach improves average accuracy by 10.5 points over Qwen3-0.6B and 5.0 points over Qwen3-1.7B.
\end{abstract}

\section{Introduction}

\begin{figure}[t]
    \centering
    \includegraphics{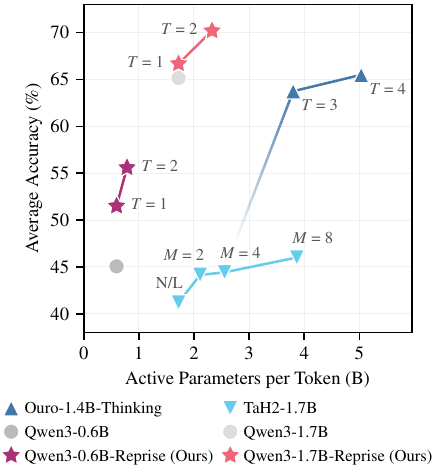}
    \caption{Benchmark accuracy versus active parameters per token. $T$ denotes the number of loop iterations for fixed-depth models, and $M$ the maximum for variable-depth models. N/L denotes non-looped models.}
    \label{fig:results}
\end{figure}

Looping has emerged as a promising approach to scaling language models (LMs), as it increases computational depth without the memory overhead of storing additional parameters. Rather than extending depth with additional layers, looped LMs repeatedly apply a set of layers that are shared across loop iterations. This enables the refinement of hidden representations in latent space, without requiring intermediate steps to be decoded into tokens. The greater computational depth can benefit tasks that require successive steps to reach a solution~\citep{saunshi-etal-2025-reasoning, geiping-etal-2025-scaling}. Recent looped LMs have demonstrated impressive performance gains on downstream tasks, including mathematical reasoning and coding~\citep{zhu-etal-2025-scaling, fu-etal-2026-think}.

Prior work towards looped LMs has primarily focused on training from scratch~\citep{geiping-etal-2025-scaling, zhu-etal-2025-scaling, prairie-etal-2026-parcae}. Ouro~\citep{zhu-etal-2025-scaling} reports state-of-the-art performance relative to its size, following an extensive training process, spanning pre-training, mid-training, and post-training. This training required over seven trillion tokens, far exceeding what is possible under academic and even some industrial budgets. In a separate direction, recent work has sought to adapt existing LMs into looped LMs. A substantial limitation of this line of work is the focus on adapting pre-trained base LMs, rather than the post-trained LMs that are deployed in practice~\citep{bae-etal-2025-relaxed, mcleish-etal-2026-teaching, fu-etal-2026-think, you-etal-2026-improving}.

Recent research on adapting existing LMs into looped LMs does not effectively extend to \emph{post-trained} LMs. Post-training seeks to refine the capabilities and behavior of pre-trained LMs through approaches such as supervised fine-tuning (SFT) and reinforcement learning (RL)~\citep{ouyang-etal-2022-training, lambert-etal-2025-tulu}. Think-at-Hard (TaH)~\citep{fu-etal-2026-think} and TaH2~\citep{you-etal-2026-improving} adapt Qwen3~\citep{yang-etal-2025-qwen} by replacing its post-training with their own stage of SFT on reasoning traces. Despite these efforts, we find that the resulting looped LMs fail to outperform the post-trained Qwen3 models (Table~\ref{tab:results-qwen3-1.7b}). LoopUS~\citep{park-etal-2026-loopus} instead adapts post-trained Qwen3 models directly through continued pre-training. However, it is evaluated only on perplexity and multiple-choice tasks, without generating tokens. We find that LoopUS performs substantially worse than the original model when generating chain-of-thought (Table~\ref{tab:results-qwen3-1.7b}).

We question whether an existing post-trained LM can be adapted into a looped LM that outperforms it, building upon the original post-training. Looping existing LMs poses two challenges. First, earlier layers are not trained to process the outputs of later layers, causing out-of-distribution hidden states. Second, additional training can degrade the capabilities introduced through post-training. To address these challenges, we propose \method{},\footnote{Following the musical terminology from \citet{geiping-etal-2025-scaling}, we name our approach \emph{\method{}}. In music, a reprise is the repetition of an earlier section, often with some variation. Similarly, we repeat existing layers with an updated input.} which starts from the behavior of the original model and refines it. We make three key contributions:
\begin{enumerate}
    \item \emph{\mechname{}} (\mechabbr{}), an architectural mechanism to enable looping within existing models, by injecting a learned projection of previous loop outputs into the original input (Section~\ref{sec:arch}).
    \item \emph{\trainname{}} (\trainabbr{}), a training method to adapt post-trained models while preserving their capabilities, by distilling from a larger teacher on reasoning traces sampled from the original model (Section~\ref{sec:train}).
    \item To the best of our knowledge, the first approach to adapt post-trained reasoning LMs into looped LMs that outperform the original LMs on challenging reasoning tasks. Across a diverse benchmark suite, \method{} improves average accuracy by 10.5 points over Qwen3-0.6B and 5.0 over Qwen3-1.7B (Figure~\ref{fig:results}).
\end{enumerate}

\section{Related Work}

\paragraph{Looped LMs.}

Looped LMs decouple computational depth from the model size through repeatedly applying a shared set of parameters~\citep{dehghani-etal-2019-universal}. While early work towards sharing parameters across layers focused on parameter efficiency~\citep{lan-etal-2020-albert, reid-etal-2021-subformer-exploring, nouriborji-etal-2023-minialbert}, recent work explores looping as a mechanism to scale inference-time compute~\citep{geiping-etal-2025-scaling, zhu-etal-2025-scaling}. Looped LMs can perform additional computation in latent space~\citep{hao-etal-2025-training, saunshi-etal-2025-reasoning, kohli-etal-2026-loop}, without generating additional chain-of-thought tokens~\citep{wei-etal-2022-chain}. A growing line of research investigates how to effectively pre-train looped LMs, exploring the architectural design~\citep{bae-etal-2025-mixture, huang-etal-2026-looped-1, zeitoun-etal-2026-hyperloop} and stability of looping~\citep{prairie-etal-2026-parcae}.

\paragraph{Adapting existing LMs.}

Recent work has sought to adapt existing LMs into looped LMs, avoiding the significant cost of pre-training from scratch. \citet{bae-etal-2025-relaxed} adapted pre-trained LMs through depth-wise low-rank adapters, although their focus was model compression. \citet{mcleish-etal-2026-teaching} and \citet{yang-etal-2026-loopcoder} introduce looping into existing LMs through continued pre-training, using tens to hundreds of billions of tokens. LoopUS~\citep{park-etal-2026-loopus} investigates adaptation under smaller training budgets, introducing auxiliary training objectives to encourage refinement of the latent state and enable adaptive halting. Instead of continued pre-training, TaH~\citep{fu-etal-2026-think} and TaH2~\citep{you-etal-2026-improving} use SFT on reasoning traces to adapt the model for looping. Both approaches use variable depth, adaptively determining the number of loop iterations on a per-token basis. TaH achieves this through a separately trained router using oracle labels, while TaH2 learns this jointly based on the reduction in loss offered by further loop iterations.

\suppressfloats[t]
\begin{figure*}[t]
    \centering
    \begin{subfigure}[b]{0.61\textwidth}
        \centering
        \includegraphics[scale=0.9]{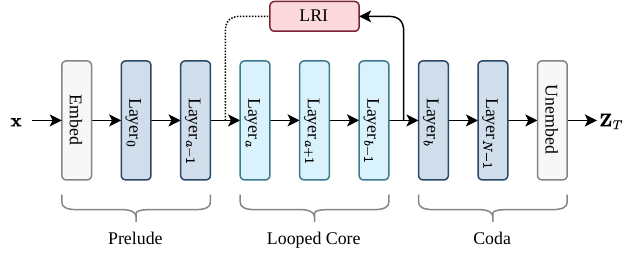}
        \caption{Looped model architecture.}
        \label{fig:architecture}
    \end{subfigure}
    \hfill
    \begin{subfigure}[b]{0.38\textwidth}
        \centering
        \includegraphics[scale=0.9]{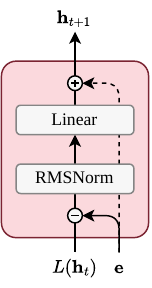}
        \caption{\mechname{} (\mechabbr{}).}
        \label{fig:mechanism}
    \end{subfigure}
    \caption{Overview of the looped model architecture. (a) The looped core is applied $T$ times between the prelude and coda of an existing LM, with \mechabbr{} forming the input to each subsequent loop iteration. (b) \mechabbr{} adds a learned projection of the normalized loop residual to the prelude output $\mathbf{e}$.}
    \label{fig:lri}
\end{figure*}

\paragraph{Post-training LMs.}

Post-training is an essential stage of LM training, eliciting capabilities from pre-trained LMs such as reasoning and instruction following~\citep{lai-etal-2025-survey}. A common approach combines supervised fine-tuning (SFT) and reinforcement learning (RL)~\citep{ouyang-etal-2022-training}. In the case of reasoning LMs, SFT trains the LM to reproduce reference reasoning traces, while RL encourages the LM to discover reasoning strategies by rewarding successful responses~\citep{yang-etal-2025-qwen, ettinger-etal-2025-olmo}. \citet{williams-etal-2026-prioritize} recently explored RL to improve latent reasoning in looped LMs, yet this was limited to LMs that have been pre-trained to support looping. Knowledge distillation~\citep{hinton-etal-2015-distilling, kim-rush-2016-sequence} offers an alternative approach, training a student model using the outputs of a teacher model. In particular, on-policy distillation (OPD) allows the student to learn from its own mistakes, through teacher supervision on self-generated sequences~\citep{agarwal-etal-2024-distillation}.

\section{Methodology}

Adapting post-trained LMs into effective looped LMs poses two fundamental challenges: (1) how to incorporate looping within an existing model, and (2) how to train the model to use looping effectively. Throughout our methodology, we follow one guiding principle: \emph{training should start from the behavior of the original model and refine it}. \mechname{} (Section~\ref{sec:arch}) gradually learns how to pass information across loop iterations, initially producing an identical computation to the original model. \trainname{} (Section~\ref{sec:train}) trains on the reasoning traces from the original model throughout, receiving token-level supervision from a larger teacher model.

\subsection{\mechname{} (\mechabbr{})}
\label{sec:arch}

\paragraph{Preliminaries.}

We partition an LM with $N$ decoder layers into three sections at indices \mbox{$0<a<b<N$}, following~\citet{geiping-etal-2025-scaling}. First, the \emph{prelude} $P$ applies the embedding layer followed by the decoder layers $0$ to $a-1$. Second, the \emph{looped core} $L$ applies decoder layers $a$ to $b-1$, which share the same parameters across loop iterations. Finally, the \emph{coda} $C$ applies decoder layers $b$ to $N-1$ followed by normalization and unembedding. Given input tokens $\mathbf{x}$, the original model therefore computes output logits $\mathbf{Z}=C(L(P(\mathbf{x})))$. In the looped model (Figure~\ref{fig:architecture}), the looped core is applied $T$ times forming the output logits $\mathbf{Z}_T=C(L(\mathbf{h}_{T}))$, where $\mathbf{h}_t$ denotes the input to loop iteration $t$.

\paragraph{Feedback mechanism.}

To incorporate looping within an existing model, we require a method to pass information from one loop iteration to the next. We refer to this as the \emph{feedback mechanism}. Perhaps the most natural feedback mechanism is to supply the hidden states from the previous loop iteration directly as the input to the next, $\mathbf{h}_{t+1}=L(\mathbf{h}_t)$. However, this poses a problem when adapting existing models, as $L$ has been trained to receive only the prelude output. Supplying $L$ with its own outputs as inputs can introduce a substantial distribution shift. 

\suppressfloats[t]
\begin{figure*}[t]
    \centering
    \hfill
    \begin{subfigure}[b]{0.49\textwidth}
        \centering
        \includegraphics[scale=0.9]{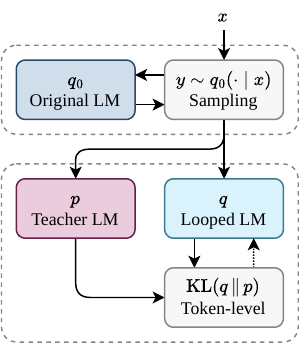}
        \caption{Sampling and distillation.}
        \label{fig:training}
    \end{subfigure}
    \hfill
    \begin{subfigure}[b]{0.49\textwidth}
        \centering
        \includegraphics[scale=0.9]{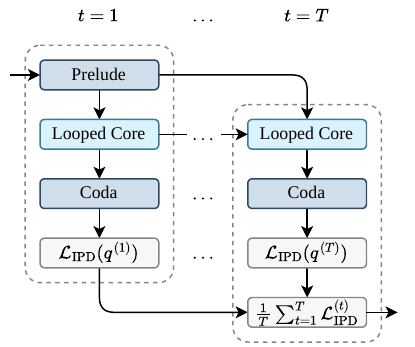}
        \caption{Loss across loop iterations.}
        \label{fig:loss}
    \end{subfigure}
    \hfill
    \caption{Overview of \trainname{} (\trainabbr{}). (a) Responses are sampled from the original LM $q_0$ before training. The looped LM $q$ is trained to minimize the token-level reverse KL divergence to the teacher LM $p$ on these responses. (b) The loss is computed at every loop iteration and averaged with equal weighting.}
    \label{fig:ipd}
\end{figure*}

\paragraph{Loop residuals.}

Instead, we start from the prelude output $\mathbf{e} = P(\mathbf{x})$ at every loop iteration. For loop iterations beyond the first, we combine the prelude output with a learned projection of the information accumulated from previous loop iterations (Figure~\ref{fig:mechanism}). We call this information the \emph{loop residual} $\mathbf{\Delta}_t$, the change in the residual stream relative to the prelude output. This yields the update:
\begin{align*}
    \mathbf{h}_1 &= \mathbf{e} \\
    \mathbf{\Delta}_t &= L(\mathbf{h}_t) - \mathbf{e} \\
    \mathbf{h}_{t+1} &= \mathbf{e} + \mathbf{W}\,\operatorname{RMSNorm}\left(\mathbf{\Delta}_t\right).
\end{align*}
Notably, the projection matrix $\mathbf{W}$ is initialized to $\mathbf{0}$ prior to training. This ensures that the model will initially reproduce the output of the original model, regardless of the number of loop iterations. 
We normalize the loop residual before projection to account for the growth in hidden state magnitude with layer depth~\citep{csordas-etal-2025-language}. We report the additional parameters introduced by \mechabbr{} in Appendix~\ref{app:architecture}.

\paragraph{Relation to input injection.}

We contrast our approach with \emph{input injection}~\citep{blayney-etal-2026-mechanistic}, which has been used in both looped LM pre-training~\citep{geiping-etal-2025-scaling} and existing LM adaptation~\citep{mcleish-etal-2026-teaching}. In these architectures, looping starts from a randomly initialized latent state, into which the prelude output is injected at every loop iteration. \mechabbr{} takes the reverse approach, starting from the prelude output and injecting information from the previous loop iterations. This ensures that \mechabbr{} is applied only between loop iterations, with the first loop iteration receiving only the prelude output.

\subsection{\trainname{} (\trainabbr{})}
\label{sec:train}

\paragraph{Preliminaries.}

Having adapted the architecture of an existing LM $q_0$ to incorporate looping, we seek to train the adapted LM $q$ such that looping improves downstream task performance, while preserving performance at the original computational depth. To this end, we employ distillation from a more capable teacher LM $p$. We denote the output distribution of $q$ at loop iteration $t$ by $q^{(t)}$.

\paragraph{Distillation objective.}

When distilling a larger LM into a smaller one, the teacher may generate complex reasoning traces that the student is not capable of reproducing~\citep{agarwal-etal-2024-distillation}. Training on such traces may therefore degrade existing reasoning capabilities. Instead, we seek to refine the reasoning capabilities that the student model has already acquired during post-training. To this end, we sample a response $y$ for each prompt $x$ from $q_0$ (Figure~\ref{fig:training}). As \mechabbr{} ensures that $q^{(t)} = q_0$ at the start of training, these responses are also samples from the looped model at every loop iteration. This enables the teacher model to provide supervision across reasoning traces that the model is already capable of generating. Specifically, we minimize the reverse KL divergence between the student and teacher distributions, averaged over all response tokens:
\begin{equation*}
    \mathcal{L}_{\mathrm{\trainabbr{}}}(q)
    = \mathbb{E}_{x,y\sim q_0,i}
    \left[\mathrm{KL}\bigl(
        q(\cdot\mid c_i)\,\|\,p(\cdot\mid c_i)
    \bigr)\right]
\end{equation*}
where $c_i = (x, y_{<i})$ denotes the prompt and the response before token $i$. We name this approach \trainname{} as the responses are sampled from the original model, which is identical to the looped model at the start of training.

\paragraph{Training across loop iterations.}

To improve the performance of the model through looping, while also preserving performance at the original computational depth, we apply \trainabbr{} at every loop iteration with equal weighting (Figure~\ref{fig:loss}):
\begin{equation*}
    \mathcal{L}(q) = \frac{1}{T} \sum_{t=1}^{T} \mathcal{L}_{\mathrm{\trainabbr{}}}(q^{(t)})
\end{equation*}
Following our principle of refining the original model, we opt to fine-tune the model with low-rank adapters~\citep{hu-etal-2022-lora}. We emphasize that unlike prior work~\citep{bae-etal-2025-relaxed, fu-etal-2026-think}, we do not use separate adapters for different loop iterations. Instead, the adapters are merged into the model after training, such that all loop iterations share the same parameters at inference time.

\paragraph{Relation to on-policy and off-policy distillation.}

Unlike \emph{on-policy} distillation~\citep{gu-etal-2024-minillm, agarwal-etal-2024-distillation}, which samples responses from the student during training, \trainabbr{} uses responses from the original model only. This has two key advantages for adapting looped LMs. First, we can generate all responses before training using a highly optimized inference engine, without sampling from the more costly looped model or requiring the engine to support looping. Second, we can use the same responses across all experiments, allowing us to compare architectures and training methods while controlling for the training data. \trainabbr{} also differs from \emph{off-policy} distillation, which typically uses responses from the teacher~\citep{kim-rush-2016-sequence}. Instead, we sample once from the original model, which \mechabbr{} makes identical to the looped model at the start of training.

\section{Experimental Setup}

\paragraph{Training.}

We adapt two existing post-trained models into looped models, Qwen3-0.6B and Qwen3-1.7B~\citep{yang-etal-2025-qwen}. We select the Qwen3 family of models to enable comparison with prior work towards adapting existing LMs~\citep{fu-etal-2026-think, park-etal-2026-loopus, you-etal-2026-improving}. For both models, we loop the middle 12 layers ($a=8$, $b=20$) of the 28 total decoder layers. For training, we use \trainabbr{} with a Qwen3-8B teacher. As training data, we use Dolci-Think-SFT~\citep{ettinger-etal-2025-olmo} as prepared by~\citet{openeurollm-2026-dolci}.

\paragraph{Evaluation.}

To evaluate all models, we use a challenging benchmark suite consisting of ten diverse tasks. For mathematical reasoning, these range from arithmetic word problems with GSM8K-Platinum~\citep{vendrow-etal-2025-large} to competition mathematics with MATH-500~\citep{lightman-etal-2024-verify}, AIME 2024~\citep{maa-2024-aime}, and AIME 2025~\citep{maa-2025-aime}. To evaluate multi-step logical, symbolic, and linguistic reasoning, we adopt BIG-Bench Hard~\citep{suzgun-etal-2023-challenging}. For code and algorithmic reasoning, we employ CRUXEval-O~\citep{gu-etal-2024-cruxeval} and LeetCode-O~\citep{li-etal-2025-codeio}. Finally, our suite also covers expert-level scientific reasoning with GPQA-Diamond~\citep{rein-etal-2024-gpqa}, multidisciplinary knowledge and reasoning with MMLU-Pro~\citep{wang-etal-2024-mmlu}, and instruction following with IFEval~\citep{zhou-etal-2023-instruction}.

\paragraph{Baselines.}

For each model size, we report (1) the originally released model (\emph{Qwen3}), (2) the looped model at one and two loop iterations (\emph{\method{}}, $T = 1$ and $T = 2$), and (3) a non-looped model trained in the same way. The latter separates the performance gains from the training process from the gains of looping. We denote all non-looped models by \emph{N/L}, including the original Qwen3 models. We additionally evaluate the released models from LoopUS~\citep{park-etal-2026-loopus}, TaH~\citep{fu-etal-2026-think}, TaH2~\citep{you-etal-2026-improving}, and Ouro~\citep{zhu-etal-2025-scaling} on the same benchmark suite. We report implementation details, including sampling and training hyperparameters, in Appendix~\ref{app:experimental-details}.

\suppressfloats[t]
\begin{table*}[t]
    \centering
    \footnotesize
    \setlength{\tabcolsep}{0.5pt}
    \begin{tabular*}{\linewidth}{@{\extracolsep{\fill}\hspace{\normaltabcolsep}}l*{11}{V}}
        \toprule
         & {Qwen3} & {LoopUS} & \multicolumn{2}{c}{TaH} & \multicolumn{4}{c}{TaH2} & \multicolumn{3}{c}{\method{} (Ours)} \\
        \cmidrule(lr){2-2} \cmidrule(lr){3-3} \cmidrule(lr){4-5} \cmidrule(lr){6-9} \cmidrule(lr){10-12}
         & {N/L} & {$T=4$} & {N/L} & {$M=2$} & {N/L} & {$M=2$} & {$M=4$} & {$M=8$} & {N/L} & {$T=1$} & {$T=2$} \\
        \midrule
        Relative Depth & 1.00 & 3.68 & 1.00 & 1.09 & 1.00 & 1.21 & 1.46 & 2.20 & 1.00 & 1.00 & 1.43 \\
        \midrule
        AIME 2024 & 46.15 & 4.79 & 9.27 & 12.50 & 11.77 & 14.48 & 14.37 & 15.21 & 48.96 & 47.71 & \bestval{53.02} \\
        AIME 2025 & 35.62 & 8.23 & 10.31 & 16.04 & 13.02 & 16.88 & 18.44 & 16.98 & 39.17 & 39.38 & \bestval{48.44} \\
        BIG-Bench Hard & 74.56 & 52.34 & 52.25 & 59.76 & 50.90 & 53.31 & 54.06 & 59.55 & 75.23 & 75.16 & \bestval{78.45} \\
        CRUXEval-O & 75.62 & 32.78 & 38.91 & 53.37 & 37.19 & 44.16 & 46.47 & 46.59 & 78.28 & 78.56 & \bestval{80.28} \\
        GPQA-Diamond & 37.63 & 22.85 & 31.06 & 33.40 & 17.74 & 20.08 & 20.27 & 22.54 & 37.69 & 36.68 & \bestval{40.09} \\
        GSM8K-Platinum & 93.26 & 74.92 & 84.88 & 86.52 & 89.78 & 91.83 & 89.97 & 91.98 & 94.15 & 94.48 & \bestval{95.72} \\
        IFEval & 70.38 & 55.68 & 24.58 & 32.72 & 37.80 & 39.60 & 38.40 & 38.82 & 75.05 & 75.18 & \bestval{75.69} \\
        LeetCode-O & 78.18 & 30.85 & 13.00 & 39.35 & 34.84 & 37.80 & 39.28 & 41.66 & 78.40 & 78.40 & \bestval{83.35} \\
        MATH-500 & 82.85 & 53.10 & 67.35 & 69.10 & 71.95 & 74.25 & 73.70 & 76.20 & 85.75 & 83.95 & \bestval{87.25} \\
        MMLU-Pro & 57.31 & 39.55 & 47.14 & 51.20 & 46.97 & 49.09 & 49.24 & 50.49 & 57.24 & 57.38 & \bestval{59.68} \\
        \midrule
        \textbf{Average} & 65.16 & 37.51 & 37.88 & 45.40 & 41.20 & 44.15 & 44.42 & 46.00 & 66.99 & 66.69 & \bestval{70.20} \\
        Change & {--} & \negval{-27.65} & \negval{-27.28} & \negval{-19.76} & \negval{-23.96} & \negval{-21.01} & \negval{-20.74} & \negval{-19.16} & \posval{+1.83} & \posval{+1.53} & \posval{+5.04} \\
        \bottomrule
    \end{tabular*}
    \caption{Accuracy of 1.7B looped models adapted from Qwen3, with the original post-trained model for reference. $T$ denotes the number of loop iterations for fixed-depth models, while $M$ denotes the maximum for variable-depth models. N/L denotes non-looped models.}
    \label{tab:results-qwen3-1.7b}
\end{table*}

\section{Results \& Discussion}

\subsection{Main Results}

\paragraph{\method{} outperforms the original post-trained model.}

Table~\ref{tab:results-qwen3-1.7b} presents the accuracy across benchmark tasks for 1.7B looped models adapted from Qwen3. We observe that \method{} outperforms the original post-trained Qwen3 model on all benchmark tasks, by an average of 5.04 points (70.20 versus 65.16). The largest improvements are from the AIME 2025 and AIME 2024 competition mathematics tasks, at +12.82 and +6.87, respectively. This is followed by +5.31 for IFEval, +5.17 for LeetCode-O, and +4.66 for CRUXEval-O. Smaller gains can be seen for the knowledge-intensive MMLU-Pro and GPQA-Diamond tasks, at +2.37 and +2.46, respectively. GSM8K-Platinum sees an increase of +2.46, although Qwen3-1.7B already scores 93.26. For Qwen3-0.6B, \method{} gains an average of 10.54 points, with losses on only GPQA-Diamond (Table~\ref{tab:results-qwen3-0.6b}, Appendix~\ref{app:additional-models}).

\paragraph{Looping improves over identical training across tasks.}

We further compare \method{} to a non-looped model that has otherwise been trained identically (Table~\ref{tab:results-qwen3-1.7b}). This baseline isolates the contribution of looping with \mechabbr{}. \method{} also outperforms this baseline across all tasks, with an average improvement of 3.21 points. Looping therefore contributes a substantial proportion of the overall performance gain. For example, \method{} outperforms Qwen3-1.7B by 12.82 points on AIME 2025, 9.27 points of which are due to looping.

\paragraph{\method{} is comparable to the non-looped model at the original computational depth.}

When using a single loop iteration ($T=1$), \method{} has an identical computational graph to the non-looped baseline. Comparing these two evaluations enables us to assess whether introducing looping degrades performance at the original computational depth. We observe the performance to be comparable, with \method{} differing by \textminus0.30 points for Qwen3-1.7B (Table~\ref{tab:results-qwen3-1.7b}), and +0.02 points for Qwen3-0.6B (Table~\ref{tab:results-qwen3-0.6b}, Appendix~\ref{app:additional-models}). In contrast, LoopUS substantially degrades performance at the original computational depth~\citep[Figure~5]{park-etal-2026-loopus}. 

\paragraph{Prior looped models perform worse than the original post-trained model.}

Table~\ref{tab:results-qwen3-1.7b} also reports results for the released models from LoopUS, TaH, and TaH2, evaluated with our setup. Relative to their own non-looped models, the variable-depth looping of TaH and TaH2 offers average gains in accuracy of up to 7.52 and 4.80 points, respectively. However, the performance of these models falls far short of Qwen3, with an average loss of 19.76 and 19.16 points for TaH ($M=2$) and TaH2 ($M=8$), respectively. This indicates that a custom SFT stage is not a substitute for wider post-training. Similarly, LoopUS sees an average loss of 27.65 points compared to Qwen3. This suggests that the gains reported on multiple-choice tasks~\citep{park-etal-2026-loopus} do not extend to chain-of-thought reasoning. We note that these results compare complete adaptation approaches, not just architectural choices, as the training and budget also differ.

\suppressfloats[t]
\begin{table*}[t]
    \centering
    \small
    \begin{tabular}{l*{3}{S@{\ }D{{(}-2.2{)}}}}
        \toprule
        & \multicolumn{6}{c}{Accuracy} \\
        \cmidrule(lr){2-7}
        Training Method & \multicolumn{2}{c}{Non-looped} & \multicolumn{2}{c}{Looped, $T=1$} & \multicolumn{2}{c}{Looped, $T=2$} \\
        \midrule
        Supervised Fine-tuning & 45.47 & {(}-19.69{)} & 47.93 & {(}-17.23{)} & 52.21 & {(}-12.95{)} \\
        Sequence-level Distillation & 59.36 & {(}-5.80{)} & 59.29 & {(}-5.87{)} & 63.73 & {(}-1.43{)} \\
        Logit Distillation (Forward KL) & 59.83 & {(}-5.33{)} & 59.53 & {(}-5.63{)} & 64.22 & {(}-0.94{)} \\
        Logit Distillation (Reverse KL) & 56.47 & {(}-8.69{)} & 56.56 & {(}-8.60{)} & 61.51 & {(}-3.65{)} \\
        On-policy Distillation & 65.90 & {(}+0.74{)} & 65.42 & {(}+0.26{)} & 67.93 & {(}+2.77{)} \\
        \midrule
        \trainname{} (Ours) & \bestval{66.99} & {(}+1.83{)} & \bestval{66.69} & {(}+1.53{)} & \bestval{70.20} & {(}+5.04{)} \\
        \bottomrule
    \end{tabular}
    \caption{Average benchmark accuracy of Qwen3-1.7B adapted with different training methods. The non-looped model is trained in the same way without looping. Bracketed values show the change relative to Qwen3-1.7B.}
    \label{tab:results-training-qwen3-1.7b}
\end{table*}

\begin{table*}[t]
    \centering
    \small
    \begin{tabular}{llSD{-1.2}}
        \toprule
        Variant & Feedback Mechanism & {Accuracy} & {Change} \\
        \midrule
        \mechname{} & $\mathbf{h}_{t+1} = \mathbf{e} + \mathbf{W}\operatorname{RMSNorm}(\mathbf{\Delta}_t)$ & \bestval{70.20} & {--} \\
        \midrule
        \textminus{} Normalization & $\mathbf{h}_{t+1} = \mathbf{e} + \mathbf{W}\mathbf{\Delta}_t$ & 68.40 & -1.80 \\
        \textminus{} Channel Mixing & $\mathbf{h}_{t+1} = \mathbf{e} + \mathbf{w} \odot \operatorname{RMSNorm}(\mathbf{\Delta}_t)$ & 68.86 & -1.34 \\
        \textminus{} Loop Residual & $\mathbf{h}_{t+1} = \mathbf{e} + \mathbf{W}\operatorname{RMSNorm}(\mathbf{e})$ & 66.71 & -3.49 \\
        \midrule
        Non-looped & -- & 66.99 & -3.21 \\
        Plain Looping & $\mathbf{h}_{t+1} = L(\mathbf{h}_t)$ & 66.90 & -3.30 \\
        Input Injection & $\mathbf{h}_1 = \mathbf{W}[\mathbf{e}; \mathbf{s}]$, \ $\mathbf{s} \sim \mathcal{N}(\mathbf{0}, \sigma^2\mathbf{I})$ & 67.29 & -2.91 \\
        & $\mathbf{h}_{t+1} = \mathbf{W}[\mathbf{e}; L(\mathbf{h}_t)]$ & & \\
        \bottomrule
    \end{tabular}
    \caption{Average benchmark accuracy of Qwen3-1.7B adapted with \trainabbr{} using different feedback mechanisms ($T=2$). The upper group ablates individual components of \mechabbr{}, while the lower group compares with the non-looped baseline and prior feedback mechanisms.}
    \label{tab:results-feedback-mechanism-qwen3-1.7b}
\end{table*}

\paragraph{\trainabbr{} outperforms conventional training methods.}

Table~\ref{tab:results-training-qwen3-1.7b} presents the average benchmark accuracy across different training methods for Qwen3-1.7B. We compare \trainabbr{} with (1) SFT~\citep{ouyang-etal-2022-training} on the reference responses, (2) sequence-level distillation~\citep{kim-rush-2016-sequence} on teacher-generated responses, (3) logit distillation~\citep{hinton-etal-2015-distilling} on teacher-generated responses, and (4) OPD~\citep{agarwal-etal-2024-distillation} with reverse KL on responses sampled from the model during training. We use the same source dataset across all methods, and the same teacher model for the distillation methods. We perform OPD for a comparable number of GPU hours to \trainabbr{} (Appendix~\ref{app:opd}). Comparing the resulting looped model ($T=2$) to Qwen3-1.7B, SFT leads to a severe degradation of 12.95 points on average. Distillation on teacher-generated responses substantially narrows the performance gap. However, sequence-level distillation still loses 1.43 points on average, while logit distillation loses 0.94 and 3.65 points with forward and reverse KL, respectively. OPD is the only other method to outperform Qwen3-1.7B, gaining 2.77 points at $T=2$, but less than one point in the other settings. \trainabbr{} achieves the highest accuracy in every setting, outperforming SFT and distillation on teacher-generated responses, as well as OPD given a comparable number of GPU hours.

\paragraph{The gain from looping is consistent across training methods.}

We observe substantial gains in performance from looping that are not specific to \trainabbr{}. Comparing the non-looped baseline with the looped model using \mechabbr{} at $T=2$, we see gains across every training method (Table~\ref{tab:results-training-qwen3-1.7b}). Specifically, looping offers an average gain of 3.21 points for \trainabbr{}, with the other methods ranging from 2.03 for OPD to 6.74 for SFT. When comparing the performance of the first and second loop iteration for the same model, the second loop iteration adds an average of 2.51 to 4.95 points. In contrast, plain looping offers no gain with \trainabbr{} (Table~\ref{tab:results-feedback-mechanism-qwen3-1.7b}), suggesting that the gain depends on \mechabbr{}.

\subsection{Ablation Studies}

\begin{figure*}[t]
    \centering
    \includegraphics{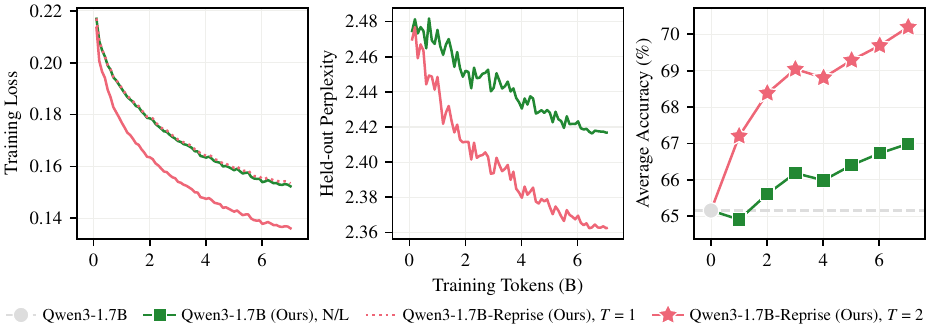}
    \caption{Training dynamics of \method{} and a non-looped (N/L) baseline for Qwen3-1.7B.}
    \label{fig:training-dynamics-qwen3-1.7b}
\end{figure*}

\paragraph{\mechabbr{} outperforms prior feedback mechanisms.}

Table~\ref{tab:results-feedback-mechanism-qwen3-1.7b} presents the average benchmark accuracy of Qwen3-1.7B adapted for looping with \trainabbr{} across several feedback mechanisms. We compare \mechabbr{} with two commonly adopted feedback mechanisms. First, plain looping, where the model takes the output of one loop iteration as the input for the next. This was proposed by \citet{dehghani-etal-2019-universal} and later adopted by looped LMs including Ouro~\citep{zhu-etal-2025-scaling}. Second, input injection, which has been adopted by looped LMs including Huginn~\citep{geiping-etal-2025-scaling} and subsequent adapted LMs~\citep{mcleish-etal-2026-teaching}. Compared to \mechabbr{}, plain looping loses an average of 3.30 points, while input injection loses 2.91 points.

\paragraph{\mechabbr{} benefits from each of its core components.}

For Qwen3-1.7B, Table~\ref{tab:results-feedback-mechanism-qwen3-1.7b} also presents an ablation of three core components from \mechabbr{}. First, we consider the removal of the loop residual, replacing the linear projection input with the prelude output. This also serves as a parameter-matched control for \mechabbr{}. Compared to \mechabbr{}, we observe an average loss of 3.49 points. This indicates the importance of the information provided by the loop residual, while additionally showing that the performance gains are not due to the additional parameters of the linear projection. Second, we examine the contribution of the linear projection. We replace this with a channel-wise scale $\mathbf{w}$, removing the possibility of channel mixing. This results in an average loss in accuracy of 1.34 points, demonstrating the benefit of a linear projection. Finally, we consider the removal of the normalization of the loop residual, which leads to an average loss of 1.80 points.

\section{Analysis}

\paragraph{\method{} generalizes to other models.}

To evaluate our approach on another model family, we additionally adapt MiniCPM5-1B~\citep{xiao-etal-2025-minicpm4}. We follow the same experimental setup as Qwen3, albeit with a MiniCPM5-2B teacher model. Similarly, we opt to match the relative depth by looping the middle 10 layers ($a=7$, $b=17$) of the total 24 decoder layers. Table~\ref{tab:results-model-families} presents the average benchmark accuracy. We observe that \method{} outperforms the original post-trained model by an average of 4.76 points, with losses on only BIG-Bench Hard (Table~\ref{tab:results-minicpm5-1b}, Appendix~\ref{app:additional-models}). Since the non-looped model improves by only 0.45 points, we can attribute most of this gain to looping.

\paragraph{\method{} is more data-efficient than the non-looped baseline.}

Figure~\ref{fig:training-dynamics-qwen3-1.7b} shows the training loss, held-out perplexity, and average accuracy during training for Qwen3-1.7B, comparing \method{} with a non-looped baseline. We observe that after approximately 1B training tokens, \method{} achieves an average accuracy of 67.20, while the non-looped baseline reaches only 66.99 after 7B tokens. \method{} therefore matches the final accuracy of this baseline with approximately 7$\times$ fewer training tokens. Throughout training, the non-looped baseline trails \method{} at every evaluation, by 2.29 to 3.21 points. Simultaneously, the loss at one loop iteration ($T=1$) closely matches the non-looped baseline, further illustrating how performance is preserved at the same computational depth. Finally, we note that the average accuracy of \method{} is still improving at the end of the epoch, raising the possibility of performance gains with further training.

\begin{table}[t]
    \centering
    \small
    \begin{tabular}{lSD{-1.2}}
        \toprule
        Model & {Accuracy} & {Change} \\
        \midrule
        MiniCPM5-1B & 60.05 & {--} \\
        \midrule
        \method{}, N/L & 60.50 & +0.45 \\
        \method{}, $T=1$ & 60.45 & +0.40 \\
        \method{}, $T=2$ & \bestval{64.81} & +4.76 \\
        \bottomrule
    \end{tabular}
    \caption{Average benchmark accuracy of MiniCPM5-1B adapted with \method{}.}
    \label{tab:results-model-families}
\end{table}

\paragraph{Revisiting fixed-depth looping.}

\citet{fu-etal-2026-think} motivate the need for variable-depth looping with the phenomenon of \emph{latent overthinking}, suggesting that applying further loop iterations to every token can be detrimental. In particular, they report that a model trained to always use two loop iterations performs worse than a non-looped counterpart, with correct predictions being changed to incorrect ones. In contrast, we find that the benefits of fixed-depth looping outweigh any such effect. We observe that using two loop iterations instead of one improves accuracy across every task for both model sizes (Tables~\ref{tab:results-qwen3-1.7b} and~\ref{tab:results-qwen3-0.6b}, Appendix~\ref{app:additional-models}). This suggests that the success of fixed-depth models depends on how exactly looping is introduced. We note that variable depth remains complementary to our approach, and could offer a way to optimize inference efficiency.

\section{Conclusion}

We present \method{}, the first approach to adapt existing post-trained reasoning LMs into looped LMs that outperform them on challenging reasoning tasks, to the best of our knowledge. \mechname{} provides a mechanism to introduce looping into an existing model, while \trainname{} refines the model on its own reasoning traces. In experiments with Qwen3-0.6B and Qwen3-1.7B across a diverse benchmark suite, \method{} outperforms the original models. It also outperforms identically trained non-looped models, while performing comparably at the original computational depth. We hope that our work enables further research towards developing competitive looped models, even on an academic budget.

\paragraph{Future work.}

While our architectural adaptations remain deliberately minimal, we are interested in exploring how more extensive changes could benefit the performance and stability of looping~\citep{zeitoun-etal-2026-hyperloop, prairie-etal-2026-parcae}. Beyond model architecture, we are also interested in exploring how performance could be further elevated through post-training~\citep{williams-etal-2026-prioritize}.

\section*{Limitations}

In this study, we do not experiment with adapting existing models larger than 1.7B, due to computational resource constraints. For the same reason, each model is trained once and we do not repeat training runs to measure variance, nor do we tune hyperparameters per model or method. While our benchmark suite covers a diverse set of tasks, it is predominantly in English, and therefore does not sufficiently evaluate multilingual capabilities. Additionally, we do not evaluate the safety of the resulting looped models, including refusal behavior and social biases.

\section*{Ethics Statement}

We believe that looped LMs offer a promising path towards improving the efficiency of LMs, which may benefit environmental sustainability and the democratization of AI. However, lowering the barrier to training more capable LMs could also facilitate malicious use. Beyond these dual-use considerations, we believe that looped LMs introduce new ethical concerns relating to safety and transparency. In particular, looped LMs perform additional computation in latent space, which may be harder to monitor than conventional chain-of-thought~\citep{korbak-etal-2025-chain, ferreira-etal-2026-sight, finnveden-etal-2026-latent}. This motivates further work on the monitorability and safe deployment of looped LMs.

\bibliography{references}

\clearpage
\appendix

\section{Additional Related Work}
\label{app:additional-related-work}

\paragraph{Alternative architectures.}

Recent work~\citep{csordas-etal-2024-moeut, lee-etal-2026-sparse, gao-etal-2026-loop} has also investigated incorporating looping within mixture-of-experts (MoE) models~\citep{shazeer-etal-2017-outrageously, fedus-etal-2022-switch}. While looped MoE architectures also share parameters across loop iterations, dynamic expert routing allows each loop iteration to use a different subset of parameters. Consequently, incorporating looping in MoE models is a less restrictive setting than looping in fully parameter-tied dense models. Beyond LMs, looping has also been applied to vision transformers (ViTs) and related architectures, using the repeated application of ViT layers to iteratively refine the representations across various tasks~\citep{byra-etal-2026-investigating, gruszczynski-etal-2026-training, bulat-etal-2026-one, olszowiec-etal-2026-path}.

\paragraph{KV caching in looped LMs.}

Looping transformer layers within the model poses a question about how the KV cache should be handled for looped layers. Traditionally, looped layers maintain their own KV cache for each loop iteration~\citep{bae-etal-2025-mixture}, although this incurs additional memory usage. Recent work has sought to share the KV cache across loop iterations to mitigate this~\citep{geiping-etal-2025-scaling}. In particular, Ouro~\citep{zhu-etal-2025-scaling} experiments with maintaining only the KV cache for the last loop iteration, demonstrating only small drops in accuracy. Alternatively, KV cache sharing can be integrated into the architecture itself. \citet{bae-etal-2025-mixture} investigate re-using the KV cache from the first loop iteration, while~\citet{monea-etal-2026-surprising} combine this with sliding window attention in subsequent loop iterations. For variable-depth looping, \citet{fu-etal-2026-think} and \citet{you-etal-2026-improving} instead concatenate the KV caches across loop iterations, enabling each loop iteration to attend to the previous ones.

\section{Additional Results}
\label{app:additional-results}

\subsection{Additional Models}
\label{app:additional-models}

\paragraph{Results for 0.6B looped models.}

In addition to Table~\ref{tab:results-qwen3-1.7b}, which covers 1.7B looped models, we also present results for 0.6B looped models adapted from Qwen3 in Table~\ref{tab:results-qwen3-0.6b}. We observe that \method{} outperforms Qwen3-0.6B across all but one task, seeing an average improvement of 10.54 points. The exception is GPQA-Diamond, with a loss of 4.99 points. However, the non-looped model sees a greater loss of 6.57 points, suggesting that this is due to training rather than looping. Compared to the non-looped baseline, \method{} improves accuracy on every task, by an average of 4.12 points.

\begin{table*}[!ht]
    \centering
    \small
    \setlength{\tabcolsep}{0.5pt}
    \begin{tabular}{@{\hspace{\normaltabcolsep}}l*{6}{V}}
        \toprule
        & {Qwen3} & \multicolumn{2}{c}{TaH} & \multicolumn{3}{c}{\method{} (Ours)} \\
        \cmidrule(lr){2-2} \cmidrule(lr){3-4} \cmidrule(lr){5-7}
        & {N/L} & {N/L} & {$M=2$} & {N/L} & {$T=1$} & {$T=2$} \\
        \midrule
        Relative Depth & 1.00 & 1.00 & 1.01 & 1.00 & 1.00 & 1.43 \\
        \midrule
        AIME 2024 & 10.42 & 0.83 & 1.46 & 21.04 & 19.90 & \bestval{30.21} \\
        AIME 2025 & 16.15 & 2.08 & 2.19 & 25.31 & 25.21 & \bestval{31.46} \\
        BIG-Bench Hard & 52.45 & 29.42 & 30.99 & 60.16 & 61.45 & \bestval{64.42} \\
        CRUXEval-O & 50.81 & 4.50 & 11.72 & 62.19 & 63.44 & \bestval{66.97} \\
        GPQA-Diamond & \bestval{27.59} & 22.10 & 13.38 & 21.02 & 20.20 & 22.60 \\
        GSM8K-Platinum & 78.80 & 63.30 & 67.37 & 87.39 & 87.24 & \bestval{89.41} \\
        IFEval & 58.13 & 11.60 & 17.38 & 64.19 & 63.68 & \bestval{64.37} \\
        LeetCode-O & 47.95 & 5.82 & 8.42 & 56.92 & 57.44 & \bestval{65.61} \\
        MATH-500 & 69.95 & 39.20 & 45.35 & 77.70 & 77.95 & \bestval{78.70} \\
        MMLU-Pro & 38.36 & 28.12 & 27.68 & 38.87 & 38.49 & \bestval{42.20} \\
        \midrule
        \textbf{Average} & 45.06 & 20.70 & 22.59 & 51.48 & 51.50 & \bestval{55.60} \\
        Change & {--} & \negval{-24.36} & \negval{-22.47} & \posval{+6.42} & \posval{+6.44} & \posval{+10.54} \\
        \bottomrule
    \end{tabular}
    \caption{Accuracy of 0.6B looped models adapted from Qwen3, with the original post-trained model for reference. $T$ denotes the number of loop iterations for fixed-depth models, while $M$ denotes the maximum for variable-depth models. N/L denotes non-looped models.}
    \label{tab:results-qwen3-0.6b}
\end{table*}

\paragraph{Results for MiniCPM5-1B.}

Table~\ref{tab:results-minicpm5-1b} presents the accuracy across benchmark tasks for MiniCPM5-1B. We observe that \method{} outperforms the original model across all but one task. The exception is BIG-Bench Hard, with a loss of 6.16 points. Similarly, the non-looped model sees a greater loss of 8.61 points. Compared to the non-looped model, \method{} improves accuracy on every task, by an average of 4.31 points.

\begin{table}[!ht]
    \centering
    \small
    \setlength{\tabcolsep}{0.2pt}
    \begin{tabular}{@{\hspace{\normaltabcolsep}}lS[table-column-width=1.55cm]*{3}{V}}
        \toprule
        & {MiniCPM5} & \multicolumn{3}{c}{\method{} (Ours)} \\
        \cmidrule(lr){2-2} \cmidrule(lr){3-5}
        & {N/L} & {N/L} & {$T=1$} & {$T=2$} \\
        \midrule
        Relative Depth & 1.00 & 1.00 & 1.00 & 1.42 \\
        \midrule
        AIME 2024 & 36.77 & 39.58 & 39.38 & \bestval{49.69} \\
        AIME 2025 & 29.06 & 32.60 & 33.54 & \bestval{41.67} \\
        BIG-Bench Hard & \bestval{73.31} & 64.70 & 65.63 & 67.15 \\
        CRUXEval-O & 61.94 & 67.72 & 67.88 & \bestval{71.91} \\
        GPQA-Diamond & 24.18 & 25.76 & 25.06 & \bestval{29.48} \\
        GSM8K-Platinum & 87.34 & 89.16 & 88.92 & \bestval{90.86} \\
        IFEval & 79.57 & 79.67 & 80.22 & \bestval{80.96} \\
        LeetCode-O & 74.35 & 72.69 & 72.95 & \bestval{78.51} \\
        MATH-500 & 85.85 & 85.90 & 84.40 & \bestval{88.75} \\
        MMLU-Pro & 48.12 & 47.27 & 46.55 & \bestval{49.10} \\
        \midrule
        \textbf{Average} & 60.05 & 60.50 & 60.45 & \bestval{64.81} \\
        Change & {--} & \posval{+0.45} & \posval{+0.40} & \posval{+4.76} \\
        \bottomrule
    \end{tabular}
    \caption{Accuracy of MiniCPM5-1B adapted with \method{}, with the original post-trained model for reference. $T$ denotes the number of loop iterations. N/L denotes non-looped models.}
    \label{tab:results-minicpm5-1b}
\end{table}

\paragraph{Comparison with Ouro-1.4B-Thinking.}

As our paper concerns the adaptation of existing LMs into looped LMs, we focus our comparisons on adapted LMs. For completeness, we also compare Qwen3-1.7B adapted with \method{} against a looped LM trained from scratch. Specifically, we also evaluate Ouro-1.4B-Thinking~\citep{zhu-etal-2025-scaling}, a looped LM in the same size class (Table~\ref{tab:results-ouro-1.4b-thinking}). Despite using less than half the active parameters (2.33B versus 5.03B), \method{} ($T=2$) outperforms Ouro ($T=4$) by an average of 4.71 points (70.20 versus 65.49). Considering evaluation tasks individually, we observe that Ouro outperforms \method{} on two of the ten tasks, MATH-500 and MMLU-Pro. We note that Ouro is trained to use four loop iterations.

\begin{table*}[!ht]
    \centering
    \small
    \setlength{\tabcolsep}{0.5pt}
    \begin{tabular}{@{\hspace{\normaltabcolsep}}l*{6}{V}}
        \toprule
         & \multicolumn{4}{c}{Ouro-1.4B-Thinking} & \multicolumn{2}{c}{\method{} (Ours)} \\
        \cmidrule(lr){2-5} \cmidrule(lr){6-7}
         & {$T=1$} & {$T=2$} & {$T=3$} & {$T=4$} & {$T=1$} & {$T=2$} \\
        \midrule
        Active Parameters (B) & 1.33 & 2.57 & 3.80 & 5.03 & 1.72 & 2.33 \\
        \midrule
        AIME 2024 & 0.00 & 24.27 & 48.12 & 52.08 & 47.71 & \bestval{53.02} \\
        AIME 2025 & 0.00 & 24.69 & 39.58 & 40.73 & 39.38 & \bestval{48.44} \\
        BIG-Bench Hard & 0.25 & 45.72 & 74.04 & 76.23 & 75.16 & \bestval{78.45} \\
        CRUXEval-O & 0.00 & 49.25 & 74.31 & 75.53 & 78.56 & \bestval{80.28} \\
        GPQA-Diamond & 0.57 & 18.37 & 38.83 & 39.02 & 36.68 & \bestval{40.09} \\
        GSM8K-Platinum & 1.28 & 90.57 & 95.00 & 95.57 & 94.48 & \bestval{95.72} \\
        IFEval & 0.14 & 15.16 & 44.32 & 49.21 & 75.18 & \bestval{75.69} \\
        LeetCode-O & 0.11 & 50.70 & 70.82 & 72.04 & 78.40 & \bestval{83.35} \\
        MATH-500 & 4.95 & 80.80 & 89.25 & \bestval{90.00} & 83.95 & 87.25 \\
        MMLU-Pro & 0.91 & 49.09 & 63.22 & \bestval{64.50} & 57.38 & 59.68 \\
        \midrule
        \textbf{Average} & 0.82 & 44.86 & 63.75 & 65.49 & 66.69 & \bestval{70.20} \\
        \bottomrule
    \end{tabular}
    \caption{Accuracy of Ouro-1.4B-Thinking, a looped LM trained from scratch, and Qwen3-1.7B adapted with \method{}. $T$ denotes the number of loop iterations. Active Parameters counts each application of a shared layer separately.}
    \label{tab:results-ouro-1.4b-thinking}
\end{table*}

\subsection{Comparison with OPD}
\label{app:opd}

\paragraph{Training budget for OPD.}

Sampling responses from the student model at every training step is substantially more expensive than training on existing responses. When sampling from a looped model implemented in Hugging Face Transformers, a full epoch of OPD would require more than 30$\times$ the GPU hours of \trainabbr{}. We therefore select the number of training steps such that OPD receives at least as many GPU hours as \trainabbr{}. Specifically, we perform 2,500 steps of OPD for looped and non-looped models, which requires 1.11$\times$ the GPU hours of \trainabbr{}. This includes the GPU hours of both response sampling with vLLM and training for \trainabbr{}, even though the sampled responses can be re-used under \trainabbr{} but not OPD. Relative to the GPU hours of \trainabbr{} training alone, OPD requires 1.37$\times$ and 1.51$\times$ for the looped and non-looped models, respectively.

\paragraph{\trainabbr{} matches the accuracy of OPD with around 30$\times$ faster training.}

To compare the efficiency of both methods, we also train Qwen3-1.7B with \trainabbr{} for the same number of steps as OPD (Table~\ref{tab:results-training-steps-qwen3-1.7b}). We observe that \trainabbr{} matches the accuracy of OPD in every setting, with differences of at most 0.19 points. This is despite training being 39$\times$ and 42$\times$ faster for the looped and non-looped models, respectively. When additionally including the GPU hours for sampling the responses used in these steps, \trainabbr{} remains 31$\times$ faster for both models. The efficiency gains of \trainabbr{} enable training for a full epoch, increasing average accuracy by a further 2.11 points for $T=2$ (Table~\ref{tab:results-training-qwen3-1.7b}).

\begin{table}[!ht]
    \centering
    \small
    \setlength{\tabcolsep}{3pt}
    \begin{tabular}{l*{3}{S@{\ }D{{(}-1.2{)}}}}
        \toprule
        & \multicolumn{6}{c}{Accuracy (2,500 Training Steps)} \\
        \cmidrule(lr){2-7}
        Method & \multicolumn{2}{c}{Non-looped} & \multicolumn{2}{c}{$T=1$} & \multicolumn{2}{c}{$T=2$} \\
        \midrule
        OPD & 65.90 & {(}+0.74{)} & 65.42 & {(}+0.26{)} & 67.93 & {(}+2.77{)} \\
        \trainabbr{} (Ours) & \bestval{66.09} & {(}+0.93{)} & \bestval{65.55} & {(}+0.39{)} & \bestval{68.09} & {(}+2.93{)} \\
        \bottomrule
    \end{tabular}
    \caption{Average benchmark accuracy of Qwen3-1.7B adapted with OPD and \trainabbr{} for the same number of training steps. Bracketed values show the change relative to Qwen3-1.7B.}
    \label{tab:results-training-steps-qwen3-1.7b}
\end{table}

\subsection{KV Cache}
\label{app:kv-cache}

\paragraph{\method{} performs comparably without a separate KV cache for each loop iteration.}

Despite parameter sharing, looped LMs often require a separate KV cache for each loop iteration. Consequently, memory usage scales with the computational depth of the model. To avoid this cost, we investigate whether we can use only the KV cache from the last loop iteration~\citep{zhu-etal-2025-scaling}. Specifically, all loop iterations share the same KV cache, but only the keys and values from the last loop iteration are retained. Table~\ref{tab:results-kv-cache} presents the performance impact of this strategy on \method{} for both model sizes. We evaluate the same trained model with each strategy, so no additional training is required. We observe that the average benchmark accuracy is comparable to maintaining a separate KV cache for each loop iteration, with a 0.12 to 0.67 difference across model sizes. This allows looped inference with the same KV cache size as the original non-looped model.

\begin{table}[!ht]
    \centering
    \small
    \begin{tabular}{lc*{2}{S}}
        \toprule
        Model & KV Size & {0.6B} & {1.7B} \\
        \midrule
        Non-looped & -- & 51.48 & 66.99 \\
        \method{} (Per-loop KV) & 1.43$\times$ & 55.60 & 70.20 \\
        \method{} (Last-loop KV) & \textbf{1.00$\times$} & 55.72 & 70.87 \\
        \bottomrule
    \end{tabular}
    \caption{Average benchmark accuracy of \method{} ($T=2$) when caching keys and values separately for each loop iteration (Per-loop KV) or only for the last loop iteration (Last-loop KV). KV Size is relative to the non-looped model.}
    \label{tab:results-kv-cache}
\end{table}

\section{Experimental Details}
\label{app:experimental-details}

\subsection{Implementation}
\label{app:implementation}

We implement our experiments using PyTorch~\citep{paszke-etal-2019-pytorch} with Hugging Face Transformers~\citep{wolf-etal-2020-transformers}, TRL~\citep{von-werra-etal-2020-trl}, and Datasets~\citep{lhoest-etal-2021-datasets}. Training and evaluation are conducted using eight NVIDIA H100 80GB GPUs. To evaluate our models, we use Inspect AI~\citep{aisi-2024-inspect} and vLLM~\citep{kwon-etal-2023-efficient}.

\subsection{Architecture}
\label{app:architecture}

\paragraph{Parameter cost of \mechabbr{}.}

\mechabbr{} uses a linear projection $\mathbf{W} \in \mathbb{R}^{d\times d}$ and an RMSNorm~\citep{zhang-sennrich-2019-root} with $d$ scales, where $d$ is the hidden dimension of the LM. In total, this introduces an additional $d^2 + d$ parameters within the model. This amounts to 1.05M parameters for Qwen3-0.6B (0.18\% of the model parameters) and 4.20M for Qwen3-1.7B (0.24\%).

\subsection{Training}
\label{app:training}

\paragraph{Data.}

The training data consists of 2.24M examples, each with a single prompt and response. We truncate examples that exceed the maximum sequence length. Table~\ref{tab:sampling-parameters} lists the parameters used to sample the responses. We hold out a further 1,024 prompts, with responses sampled from Qwen3-32B, to compute the perplexity in Figure~\ref{fig:training-dynamics-qwen3-1.7b}.

\begin{table}[!ht]
\centering
\small
\setlength{\tabcolsep}{5pt}
\begin{tabular}{lcccc}
\toprule
 & & \multicolumn{3}{c}{Evaluation} \\
\cmidrule(lr){3-5}
Parameter & Training & Qwen3 & MiniCPM5 & Ouro \\
\midrule
Temperature & 1.0 & 0.6 & 0.9 & 1.0 \\
Top-$p$ & -- & 0.95 & 0.95 & 0.7 \\
Top-$k$ & -- & 20 & -- & -- \\
\bottomrule
\end{tabular}
\caption{Sampling parameters for training and evaluation. Training covers all responses sampled from the original, student, and teacher models. Dashes denote parameters that are not used.}
\label{tab:sampling-parameters}
\end{table}

\paragraph{Optimization.}

Table~\ref{tab:hyperparameters} lists the hyperparameters used for \method{}. We use the same hyperparameters across all models, including the non-looped models and the training methods in Table~\ref{tab:results-training-qwen3-1.7b}. Each model is trained for a single epoch, with the exception of OPD and the \trainabbr{} models trained for 2,500 steps in Table~\ref{tab:results-training-steps-qwen3-1.7b}. We apply LoRA to all linear layers except the unembedding layer, while the parameters introduced by \mechabbr{} are trained directly.

\begin{table}[!ht]
\centering
\small
\begin{tabular}{ll}
\toprule
Hyperparameter & Value \\
\midrule
Optimizer & AdamW ($\beta_1 = 0.9$, $\beta_2 = 0.95$) \\
Learning rate & $2 \times 10^{-4}$ \\
Schedule & Linear, 5\% warmup \\
Gradient clipping & 1.0 \\
Batch size & 32 \\
Sequence length & 4,096 \\
Steps & 70,141 \\
LoRA & $r = 256$, $\alpha = 32$ \\
Random seed & 42 \\
\bottomrule
\end{tabular}
\caption{Training hyperparameters.}
\label{tab:hyperparameters}
\end{table}

\subsection{Evaluation}
\label{app:evaluation}

Table~\ref{tab:sampling-parameters} lists the sampling parameters used for evaluation and training. For evaluation, we use the parameters recommended for each model family, namely Qwen3 in thinking mode~\citep{yang-etal-2025-qwen}, MiniCPM5-1B~\citep{xiao-etal-2025-minicpm4}, and Ouro~\citep{zhu-etal-2025-scaling}. For the models adapted from Qwen3 (LoopUS, TaH, TaH2, and \method{}), we follow the same sampling parameters. We sample up to 32,768 tokens per response. Table~\ref{tab:benchmark-data} lists the number of problems, repeats, and samples for each evaluation task.

\begin{table}[!ht]
\centering
\small
\begin{tabular}{lrrr}
\toprule
Task & Problems & Repeats & Samples \\
\midrule
AIME 2024 & 30 & 32 & 960 \\
AIME 2025 & 30 & 32 & 960 \\
BIG-Bench Hard & 6,509 & 1 & 6,509 \\
CRUXEval-O & 800 & 4 & 3,200 \\
GPQA-Diamond & 198 & 8 & 1,584 \\
GSM8K-Platinum & 1,209 & 4 & 4,836 \\
IFEval & 541 & 4 & 2,164 \\
LeetCode-O & 2,207 & 4 & 8,828 \\
MATH-500 & 500 & 4 & 2,000 \\
MMLU-Pro & 12,032 & 1 & 12,032 \\
\midrule
Total & 24,056 & & 43,073 \\
\bottomrule
\end{tabular}
\caption{Number of problems, repeats, and samples for each evaluation task.}
\label{tab:benchmark-data}
\end{table}

\end{document}